\RequirePackage[T1]{fontenc}
\documentclass[letterpaper,10pt,conference]{ieeeconf}

\IEEEoverridecommandlockouts
\usepackage{fontspec}
\defaultfontfeatures{Ligatures=TeX}
\usepackage{amsmath,amssymb,bm}
\usepackage{graphicx}
\usepackage{tikz}
\usetikzlibrary{arrows.meta}
\usepackage{capt-of}
\usepackage{booktabs}
\usepackage{makecell}
\usepackage{multirow}
\usepackage{array}
\usepackage{xcolor}
\usepackage{url}
\usepackage{placeins}
\usepackage{flushend}
\usepackage[nocompress]{cite}
\usepackage{algorithm}
\usepackage{algpseudocode}
\usepackage[hidelinks,unicode]{hyperref}
\hypersetup{
  pdftitle={Beyond Incremental Trajectory: Diffusion Policy for Visual Navigation Centered on Absolute Trajectory Representations},
  pdfauthor={Yuan Ding, Bingxu Zhu, Nan Luo, Mingbo Zhang, Yuhan Wang, Ke Li, Chaoqi Xu, Gang Liu, Quan Wang}
}

\makeatletter
\let\ArcDPOriginalRuled\fs@ruled
\renewcommand\fs@ruled{%
  \ArcDPOriginalRuled
  \def\@fs@pre{\vspace{4pt}\hrule height.8pt depth0pt \kern2pt}%
}
\renewcommand\floatc@ruled[2]{\footnotesize{#1} #2\par}
\makeatother

\newcommand{\dash}{--}
\newcommand{\best}[1]{\textbf{#1}}
\newcommand{\second}[1]{\underline{#1}}

\newcommand{\ArcDPMethodFigure}{%
  \includegraphics[width=0.90\textwidth]{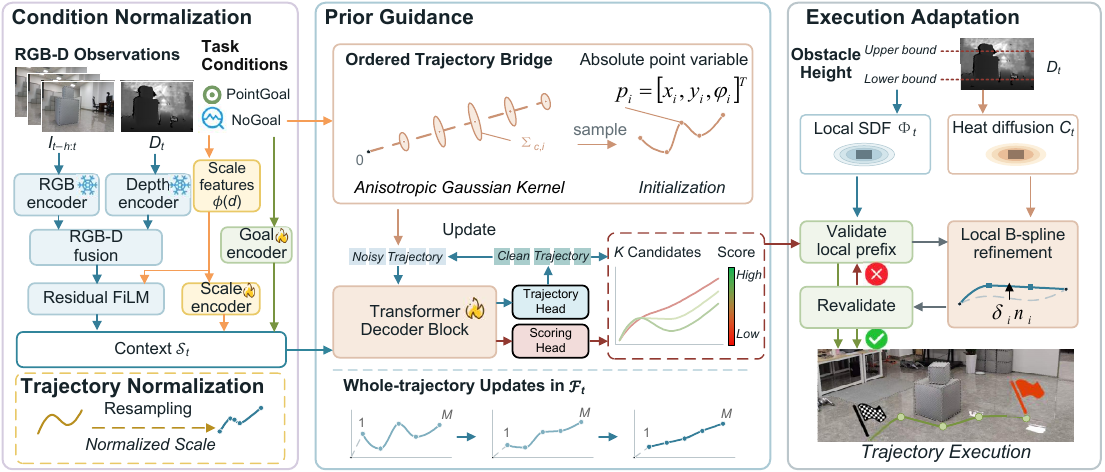}%
}

\title{\LARGE\bfseries
Beyond Incremental Trajectory: Diffusion Policy for Visual Navigation Centered on Absolute Trajectory Representations\par\vspace{-5pt}
}
\author{Yuan Ding, Bingxu Zhu, Nan Luo$^{*}$, Mingbo Zhang, Yuhan Wang,\\
Ke Li, Chaoqi Xu, Gang Liu, and Quan Wang\\
{\small Xidian University, Xi'an, China \quad $^{*}$Corresponding author}}

\begin{document}

\newcommand{\ArcDPTeaser}{%
\begin{minipage}{\textwidth}
  \centering
  \includegraphics[width=0.82\textwidth]{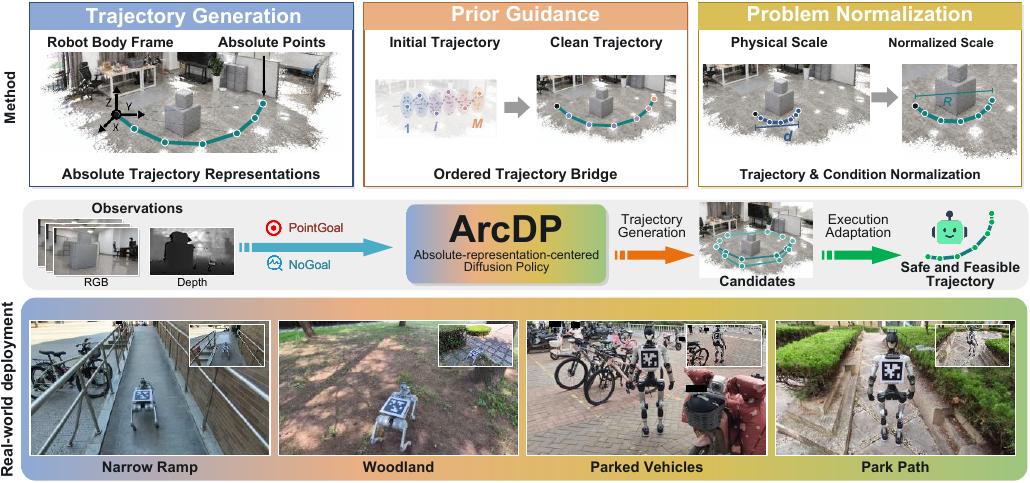}
  \captionof{figure}{
  The overview and real-world deployment of the proposed ArcDP.
  The top row shows absolute trajectory points in the robot body frame,
  Ordered Trajectory Bridge guidance, and trajectory and condition normalization.
  The middle row shows RGB-D observations and PointGoal or NoGoal conditions
  driving candidate generation and execution adaptation.
  The bottom row shows Unitree Go2 on a narrow ramp and in woodland,
  and Unitree G1 around parked vehicles and on a park path.
  }
  \label{fig:teaser}
\end{minipage}
\par\vspace{4pt}
}
\IEEEaftertitletext{\vspace{-12pt}\ArcDPTeaser}

\maketitle
\thispagestyle{empty}
\pagestyle{empty}

\begin{abstract}
Visual navigation seeks continuous closed-loop generation of safe, coherent, executable trajectories from onboard visual observations. Diffusion-based navigation policies commonly generate sequences of motion increments, causing inference errors to accumulate and impair executability and geometric quality of generated trajectories. We propose ArcDP, an absolute-representation-centered diffusion policy for visual navigation. While preserving the global geometric correlations of trajectory points during training and generation, it eliminates the error accumulation introduced by incremental representation, enabling training, inference, and execution to operate around the same trajectory object. To guide trajectory generation, we construct a novel Ordered Trajectory Bridge (OTB) according to navigation conditions, introducing coarse-grained geometric priors into candidate initialization and training. Multi-source training samples are organized by geometric resampling and normalization, enabling the model to learn the geometric characteristics within a unified problem space, and generate diverse candidate trajectories. An execution adaptation module is then designed to perform local geometric refinement, providing a feasible track intended for robot dimensions and motion constraints. On the PointGoal task in Scene-N1, ArcDP ranks highest in overall success rate (SR: 77.7\%) and success weighted by path length (SPL: 74.5\%) among the state-of-the-art methods compared. In the NoGoal exploration task, its exploration area and episode duration also remain at a leading level. Indoor and outdoor real-world experiments conducted on the Unitree Go2 and G1 further verify the deployment feasibility of the complete system on quadruped and humanoid robot platforms.
\end{abstract}

\section{Introduction}

Robot visual navigation continuously plans safe, coherent, executable local trajectories from onboard vision and task conditions in closed-loop control.
Learning-based methods imitate expert trajectories to predict future motion directly from visual observations~\cite{Shah2023GNM,Shah2023ViNT,Wei2026NavOL}.
Diffusion policies can efficiently generate diverse candidates under identical conditions, supporting decisions in complex environments~\cite{Chi2023DiffusionPolicy,Sridhar2024NoMaD,Cai2026NavDP,Ren2025NaviBridger,Li2025FloNa,Stamatopoulou2024DiPPeST}.
However, candidate diversity guarantees neither path quality nor executability~\cite{Xiao2025SafeDiffuser}.
Trajectories may exhibit irregular curvature or deviate from navigation goals.
Even if the trajectory points themselves avoid obstacles, the robot may still be unable to pass safely due to its own dimensions or motion constraints.
To generate smooth, goal-consistent trajectories requires learning how motion segments cohere into an entire trajectory and inferring navigation intent from visual observations and task conditions.
These requirements motivate designing a suitable motion representation, along with the accompanying training and generation strategies for diffusion-based visual navigation.

Existing approaches commonly predict successive trajectory changes using relative motion representations~\cite{Sridhar2024NoMaD,Cai2026NavDP}.
Trajectory positions depend on stepwise accumulation of motion increments, and local prediction deviations may propagate along the trajectory. To improve trajectory quality, other methods guide the generation process through information priors, task costs, or bridge models~\cite{Ren2025NaviBridger,Zeng2025NaviDiffusor,Luo2026StepNav,Liu2026BridgePolicy,Luan2026RSBM}.
These studies show that motion representation and guidance jointly influence trajectory generation.
SanD-Planner~\cite{Wang2026SanDPlanner} directly generates B-spline control points without incremental reconstruction, improving smoothness and demonstrating the potential of absolute trajectory representations.
For strategies that directly generate absolute trajectory point sequences, it is necessary to transform task conditions into geometric priors during both training and inference, so that trajectory generation unfolds around task-relevant path shapes.

To address these issues, this paper proposes ArcDP, a diffusion-based visual navigation policy oriented toward absolute trajectory geometric modeling. The core idea is to use a sequence of absolute trajectory points in the body coordinate frame as the denoising variable, thereby eliminating the incremental propagation of local prediction errors to subsequent positions and enabling the model to directly correct trajectory geometry. On this basis, navigation conditions constrain trajectory learning and generation, and the robot’s body attributes are incorporated for execution adaptation of the trajectory, supporting smooth and safe robot navigation.
Fig.~\ref{fig:teaser} summarizes ArcDP's design and real-world deployment.
Our main contributions are:

\begin{itemize}
  \item Proposes a diffusion-based visual navigation framework centered on absolute trajectory representation, eliminating the error accumulation introduced by incremental representation and generating smooth trajectories with high feasibility.

  \item Designs the Ordered Trajectory Bridge (OTB), a novel task-conditioned distribution model for trajectory initialization, providing geometric prior guidance for absolute trajectory inference.

  \item Establishes a training mechanism with normalized scale constraints, organizing multi-source trajectory samples in a unified scale space, constructing a data foundation for learning diverse trajectories.

  \item By incorporating robot dimensions and motion constraints, an execution adaptation module is developed for the refinement of trajectory geometry, improving executability across embodiments.
  
  \item Conducts simulation experiments and ablation studies on the Scene-N1 dataset to validate the superiority of the proposed framework. Real-world evaluations across two Unitree robots further verify its practical deployability.

\end{itemize}

\begin{figure*}[!t]
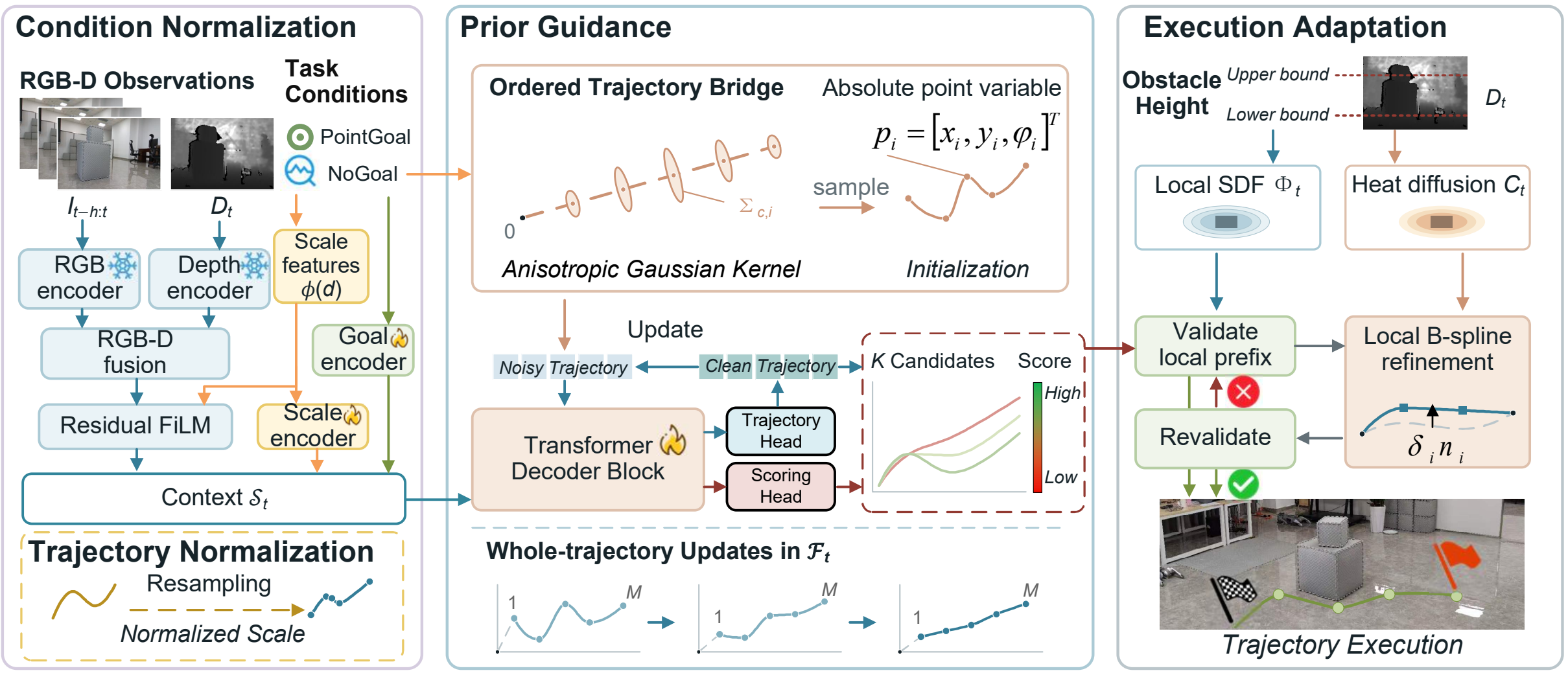

  \vspace*{4pt}
  \centering
  \ArcDPMethodFigure
  \caption{
  The architecture of the proposed ArcDP.
  The left panel combines RGB-D features modulated by residual FiLM
  with task and scale encodings into context $\mathcal S_t$;
  the dashed inset shows trajectory resampling and normalization.
  The center shows OTB initialization, Transformer trajectory and scoring
  heads, and whole-trajectory denoising in $\mathcal F_t$.
  The right panel checks candidates in score order using a depth-derived SDF.
  Candidates passing the initial local-prefix check are executed directly;
  others undergo B-spline refinement with heat-diffusion costs and revalidation.
  }
  \label{fig:method}
\end{figure*}

\section{Related Work}

\subsection{Learning-Based Visual Navigation}

Learning-based navigation uses shared data and task conditioning to improve navigation across environments and robot platforms.
GNM~\cite{Shah2023GNM} and ViNT~\cite{Shah2023ViNT} aggregate navigation data across environments and platforms to learn transferable shared policies.
NoMaD~\cite{Sridhar2024NoMaD} combines goal masking and diffusion-based action generation in one policy for goal-directed navigation and goal-agnostic exploration.
iPlanner~\cite{Yang2023iPlanner} and ViPlanner~\cite{Roth2024ViPlanner} incorporate geometric traversability or visual semantic constraints into local path learning to improve safety and scene adaptability.

Recent navigation policies enrich state representations and candidate evaluation.
NavDP~\cite{Cai2026NavDP} jointly learns trajectory generation and evaluation using shared visual context.
LoGoPlanner~\cite{Peng2026LoGoPlanner} incorporates visual geometry learning over long temporal contexts and implicit robot state estimation into navigation.
WAM-Nav~\cite{Yang2026WAMNav} jointly models motion trajectories and latent visual predictions.
These studies improve environmental understanding, task adaptation, and candidate evaluation.
Further work on trajectory modeling and policy learning is needed to align predicted trajectory geometry with robot execution requirements.

\subsection{Diffusion-Based Trajectory Generation}

\textbf{Motion representation.}
Diffusion-based robot decision-making requires specifying denoising variables~\cite{Liu2024DiPPeR}.
Diffusion Policy~\cite{Chi2023DiffusionPolicy} and 3D Diffusion Policy~\cite{Ze2024DP3} formulate visuomotor control as conditional action-sequence denoising.
Diffuser and Motion Planning Diffusion study generative planning over state--action sequences~\cite{Janner2022Diffuser} and robot motion trajectories~\cite{Carvalho2023MPD}, respectively.
NoMaD~\cite{Sridhar2024NoMaD} and NavDP~\cite{Cai2026NavDP} generate visual navigation candidates with incremental representations.
SanD-Planner~\cite{Wang2026SanDPlanner} generates B-spline control points in the robot frame, organizing path generation through compact parameterization, curve continuity, and local support.
Motion parameterization thus determines what the model directly learns and refines.
Geometrically organizing these variables while supporting local corrections and retaining global geometric relationships warrants further study.

\textbf{Trajectory generation.}
Standard diffusion models typically use predefined Gaussian source distributions~\cite{Ho2020DDPM,Song2021DDIM,Song2021SDE,Karras2022EDM}.
Flow matching learns distribution transformations by regressing the velocity field along a prescribed probability path~\cite{Lipman2023FlowMatching}.
Diffusion and Schr\"odinger bridges study generative processes between endpoint distributions~\cite{DeBortoli2021DSB,Liu2023I2SB,Li2023BBDM,Zhou2024DDBM,Tong2024SF2M}.
FlowNav~\cite{Gode2025FlowNav} learns action generation by conditional flow matching, using visual features from a pretrained monocular depth model to enhance perception.
SIDP~\cite{Zhang2026SIDP} improves navigation policy efficiency and robustness through self-imitation training.

Visual navigation uses prior trajectories, task costs, and structured generative priors to organize candidates and improve task adaptability~\cite{Ren2025NaviBridger,Zeng2025NaviDiffusor,Luo2026StepNav,Luan2026RSBM}.
For general visuomotor control, BridgePolicy explores incorporating observations into diffusion bridge generation~\cite{Liu2026BridgePolicy}.
Motion parameterization and generative priors thus jointly influence candidate trajectories.
How trajectory representations, conditional priors, and physical scale can jointly improve geometric quality and task consistency requires further study.

\section{Problem Formulation}
\label{sec:problem_modeling}

Robot visual navigation is a continuous trajectory generation problem under the constraints of observations and task condition. At each step, the navigation goal is given as the task condition, and trajectories are inferred based on visual observations. 
At planning step $t$, inputs comprise an image sequence $I_{t-h:t}$, depth map $D_t$, and task condition $c$.
The model generates $K$ candidates and selects the most suitable for execution.
Candidate generation is defined as:
\begin{equation}
  \bigl\{\mathcal{X}^{(k)}\bigr\}_{k=1}^{K}
  = \mathcal G_{\theta}\!\left(I_{t-h:t},D_t,c\right)
  \label{eq:trajectory_mapping}
\end{equation}
where $\mathcal G_{\theta}$ denotes the diffusion inference model with parameters $\theta$.
Each trajectory $\mathcal{X}^{(k)}=[\tilde{\mathbf p}_1,\ldots,\tilde{\mathbf p}_M]$ has $M$ elements, with $\tilde{\mathbf p}_i$ as a trajectory point.

The representation of the generation variable $\mathcal X$ determines the trajectory reconstruction and error propagation.
The relative incremental representation constructs the generation variables from the motion differences $\Delta\mathbf p_i$ between adjacent trajectory points, and the errors of the individual increments affect the positions of subsequent trajectory points through accumulation.
If the absolute coordinates of trajectory points can be generated directly in a unified reference frame, then the incremental trajectory recovery can be avoided, thereby ensuring the quality of trajectory generation.

At each planning step $t$, define $\mathbf p_i=[x_i,y_i,\varphi_i]^\top$ as a trajectory variable (including position and orientation) in the current robot body frame $\mathcal F_t$.
Then, the initial noisy trajectory $\mathcal{X}_n$ can be constructed.
Let $\hat{\mathcal{X}}$ denote the expert trajectory and $\mathcal C=(I_{t-h:t},D_t,c)$ the visual and task conditions.
We infer a clean trajectory $\mathcal{X}_0$ from $\mathcal{X}_n$ and $\mathcal C$ in $n$ denoising steps.
At step $\ell$, the optimal point $\mathbf p_i^\star$ is estimated by minimizing the mean squared error:
\begin{equation}
  \begin{aligned}
    \mathbf p_i^\star
    &=\operatorname*{arg\,min}_{\mathbf p_i}
      \int\|\mathbf p_i-\hat{\mathbf p}_{i}\|_2^2\cdot
      p(\hat{\mathbf p}_{i}\mid\mathcal X_{n-\ell+1},\mathcal C)
      \,\mathrm d\hat{\mathbf p}_{i}
  \end{aligned}
  \label{eq:absolute_denoising}
\end{equation}
Here, $p(\cdot)$ is the conditional distribution of the expected noise-free trajectory point, i.e., expert trajectory point $\hat{\mathbf p}_{i}$.

Each denoising step adjusts all trajectory points once.
Let $G=[g_{ij}]_{1\le i,j\le M}$ be the state dependency matrix, with $g_{ij}$ describing the dependency coefficient of the $i$-th point on the $j$-th point.
For relative representations, $G$ is a lower triangular matrix: $g_{ij}=1$ for $j\le i$ and zero otherwise.
For absolute representations, $G$ is the identity matrix.
Let $\mathbf p_i^{n-\ell}$ denote point $i$ after $\ell$ denoising steps, and $\Delta\mathbf p_i^{n-\ell}$ its adjustment at step $\ell$.
For absolute representations, $G=I$ gives
\begin{equation}
  \begin{aligned}
    \mathbf p_i^{n-\ell}
      &=\mathbf p_i^{n-\ell+1}
        +\sum_{j=1}^{M}g_{ij}\Delta\mathbf p_j^{n-\ell} \\
      &=\mathbf p_i^{n-\ell+1}+\Delta\mathbf p_i^{n-\ell}
  \end{aligned}
  \label{eq:denoising_adjustment}
\end{equation}

Therefore, the absolute representation eliminates the internal state dependencies among trajectory points, so that the adjustment only affects the corresponding trajectory point itself, while the overall geometric relationship can be preserved through joint conditional estimation with the complete trajectory and navigation condition as inputs.

\section{Method}

The proposed ArcDP constructs a diffusion-based trajectory generation framework for robot visual navigation centered on absolute trajectory representation.
As shown in Fig.~\ref{fig:method}, it takes RGB-D features from a visual encoder~\cite{Oquab2024DINOv2}, task conditions and scale features as input, and uses a shared Transformer trained by offline imitation learning on expert trajectories. In a normalized problem space, an Ordered Trajectory Bridge guides generation. Ranked candidates are rescaled and refined by execution adaptation into feasible trajectories satisfying robot constraints.

\subsection{Problem Normalization}

\textbf{Trajectory normalization.}
We normalize expert trajectories across motion ranges while preserving their geometry as much as possible.
Quality-screened trajectories are transformed into the robot body frame at the corresponding planning step.
Curvature-aware resampling allocates more points to regions with greater geometric variation.
Sampled points are scaled into normalized trajectory space for supervision.
Physical scale $d$ is the intended trajectory's start-to-end distance; $R$ is the normalization radius:
\begin{equation}
  (\bar x_i,\bar y_i)
  =\frac{R}{d}(\hat{x}_i,\hat{y}_i)
  \label{eq:scale}
\end{equation}
This makes trajectory geometry more comparable across motion ranges.

\textbf{Condition normalization.}
To align observations with normalized trajectory space, we condition the model on physical scale $d$ and modulate visual features $H_t$ using residual FiLM~\cite{Perez2018FiLM} (Eq.~\eqref{eq:film}), where the scale feature is constructed as $\phi(d)=[d,\log d,R/d,d/R]^\top$.
\begin{equation}
  \label{eq:film}
  \bar H_t
  = \operatorname{FiLM}(H_t;\phi(d))
\end{equation}
The modulated visual features $\bar H_t$, navigation conditions, and scale encoding form the scale-conditioned context $\mathcal S_t$.
The shared Transformer uses it for trajectory generation and candidate scoring.

\textbf{Auxiliary goal-awareness loss.}
An auxiliary loss promotes accurate goal encoding in normalized trajectory space.
During training, an auxiliary head regresses the normalized expert endpoint $\bar{\mathbf p}_{0,M}$ from the goal encoding.
Writing its prediction as $\mathbf p^{\mathrm{aux}}_{0,M}$, the auxiliary loss is defined as follows:
\begin{equation}
  \mathcal L_{\mathrm{aux}}
  = \operatorname{MSE}\!\left(
      \mathbf p^{\mathrm{aux}}_{0,M},\bar{\mathbf p}_{0,M}
    \right)
  \label{eq:auxloss}
\end{equation}

\subsection{Prior Guidance}
\label{sec:generation}

\textbf{Task-conditioned prior.}
Task conditions specify point goals or exploration goals expressing safe forward intent.
They encode motion intent, including direction and distance.
The task-conditioned navigation anchor $\mathbf a_c$ in normalized trajectory space defines the initial bridge distribution and explicitly constrains trajectory endpoints during training.
This prior guides training and inference.
Perturbing the anchor position when constructing the source distribution diversifies initial trajectory structures.

\textbf{Ordered Trajectory Bridge.}
We propose the Ordered Trajectory Bridge (OTB), a task-conditioned distribution for initializing trajectory generation.
At each planning step, OTB places $M$ ordered, equally spaced means between the origin of $\mathcal F_t$ and $\mathbf a_c$.
An anisotropic Gaussian $\mathcal N_{\mathrm{aniso}}$ is centered at each mean.
Its planar equal-density contours are ellipses, with minor and major axes parallel and perpendicular to the origin-to-goal direction, respectively.
Sampling one position per Gaussian yields the complete initial trajectory $\mathcal X_n=\{\mathbf p_{n,1},\ldots,\mathbf p_{n,M}\}$:
\begin{equation}
  \mathcal{X}_n
  \xleftarrow{\mathrm{sample}}
  \left\{
    \mathcal N_{\mathrm{aniso}}\!\left(
      \frac{i}{M}\mathbf a_c,\Sigma_{c,i}
    \right)
  \right\}^M_{i=1}
  \label{eq:otb}
\end{equation}
The covariance $\Sigma_{c,i}$ depends on task condition and point index.
Larger variances near the bridge center give corresponding points greater freedom.

Equally spaced means order the point sequence's progression.
Smaller axial perturbations keep initial points near their progression positions, while larger normal perturbations diversify path shapes through lateral offsets.
Samples from this distribution are used for training perturbations and inference initialization.

\textbf{Expert trajectory augmentation.}
Let $\hat{\mathcal X}_0$ denote a normalized expert trajectory.
Augmented inputs are linear interpolations between $\hat{\mathcal X}_0$ and an initial trajectory $\mathcal X_n$ at perturbation level $s$.
Larger $s$ produces samples closer to $\mathcal X_n$.
Conditioned on $\mathcal S_t$, the shared Transformer predicts a complete trajectory from the input trajectory and perturbation level.
Training minimizes squared error between predicted points $\mathbf p_{0,i}^{\mathrm{pred}}$ and corresponding normalized expert points $\hat{\mathbf p}_{0,i}$:
\begin{equation}
  \mathcal L_{\mathrm{traj}}
  = \frac{1}{M}
    \sum_{i=1}^{M}
    \left\|
      \mathbf p_{0,i}^{\mathrm{pred}}
      -\hat{\mathbf p}_{0,i}
    \right\|_2^2
  \label{eq:trajloss}
\end{equation}
This loss supervises predicted positions and headings to recover expert trajectories across perturbation levels.
At inference, OTB samples initialize candidates, which undergo multiple denoising steps under navigation conditions.

\begin{figure*}[!t]
  \vspace*{4pt}
  \centering
  \includegraphics[width=0.90\textwidth]{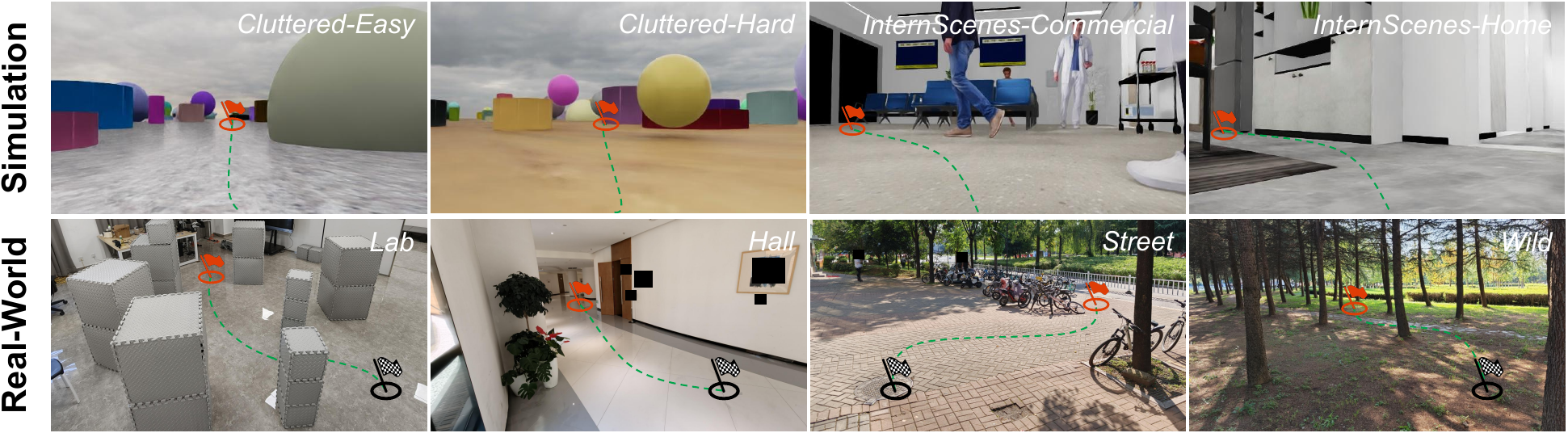}
  \caption{
  Simulation (top) and indoor/outdoor real-world (bottom) evaluation environments, from left to right.
  Top: Cluttered-Easy, Cluttered-Hard, InternScenes-Commercial, and InternScenes-Home.
  Bottom: laboratory maze (Lab), halls and corridors (Hall), commercial street (Street),
  and forest (Wild).
  }
  \label{fig:environments}
\end{figure*}

\subsection{Candidate Evaluation}

Given visual and task context $\mathcal S_t$, the shared Transformer extracts candidate features for a scoring head to evaluate trajectory quality.
Score targets are constructed from distances to obstacle boundaries.
They penalize collision risk and insufficient clearance while rewarding trajectories through clear space.
The scoring loss is as follows:
\begin{equation}
  \mathcal L_{\mathrm{score}}
  = (q_{\mathrm{exp}}-y_{\mathrm{exp}})^2
    +(q_{\mathrm{aug}}-y_{\mathrm{aug}})^2
  \label{eq:scoreloss}
\end{equation}
The model is trained to match expert and augmented trajectory scores $q_{\mathrm{exp}}$ and $q_{\mathrm{aug}}$ to targets $y_{\mathrm{exp}}$ and $y_{\mathrm{aug}}$, respectively.

Then, the trajectory prediction loss $\mathcal L_{\mathrm{traj}}$, scoring loss $\mathcal L_{\mathrm{score}}$, and auxiliary goal-awareness loss $\mathcal L_{\mathrm{aux}}$ are jointly minimized:
\begin{equation}
  \mathcal L
  = \lambda_{\mathrm{traj}}\mathcal L_{\mathrm{traj}}
  + \lambda_{\mathrm{score}}\mathcal L_{\mathrm{score}}
  + \lambda_{\mathrm{aux}}\mathcal L_{\mathrm{aux}}
  \label{eq:loss}
\end{equation}
The weights balance expert supervision, scoring accuracy, and goal awareness.
At inference, candidates are ranked by score, physical scale is restored, and execution adaptation is applied for validation and refinement.

\subsection{Execution Adaptation}

Execution adaptation checks the candidate trajectories in descending order of scores against the robot sizes and motion constraints.
A trajectory that passes the initial check is executed directly; otherwise, it is refined using depth observations and revalidated.

We construct a local signed distance field $\Phi_t$ and heat diffusion cost grid $C_t$ from depth $D_t$.
A B-spline is fitted to the candidate requiring refinement.
In $C_t$, heat decreases from obstacle centers toward boundaries, yielding refinement gradients.
The offsets $\boldsymbol\delta$ of interior B-spline control points $\mathbf b_j$ along local normals $\mathbf n_j$ are then optimized.
For the adjusted spline $\Gamma_{\boldsymbol\delta}$, the objective is defined as:
\begin{equation}
  \begin{split}
    \boldsymbol\delta^\star
    ={}&
    \operatorname*{arg\,min}_{|\delta_j|\leq\delta_{\max,j}}
    \Big\{
      w_{\mathrm{clr}}
      \bigl\|
        \mathbf r_{\mathrm{clr}}
        (\Gamma_{\boldsymbol\delta},\Phi_t)
      \bigr\|_2^2
      \\
      &\quad+
      w_{\mathrm{heat}}
      \bigl\|
        \mathbf r_{\mathrm{heat}}
        (\Gamma_{\boldsymbol\delta},C_t)
      \bigr\|_2^2
      +
      w_{\mathrm{off}}\|\boldsymbol\delta\|_2^2
      \\
      &\quad+
      w_2\|\mathbf r_2(\boldsymbol\delta)\|_2^2
      +
      w_3\|\mathbf r_3(\boldsymbol\delta)\|_2^2
    \Big\}
  \end{split}
  \label{eq:execution_adaptation}
\end{equation}
Residual $\mathbf r_{\mathrm{clr}}(\cdot)$ penalizes obstacles within required trajectory clearance; $\mathbf r_{\mathrm{heat}}(\cdot)$ captures heat cost along the trajectory.
Bounds and regularization limit displacement from the original candidate.
Residuals $\mathbf r_2(\cdot)$ and $\mathbf r_3(\cdot)$ represent second- and third-order trajectory smoothness, respectively.
Algorithm~\ref{alg:adapt} summarizes the procedure.

\begin{algorithm}[t]
\footnotesize
\caption{Execution Adaptation}
\label{alg:adapt}
\begin{algorithmic}[1]
\Require Candidates in physical units
$\{\mathcal X^{(k)}\}_{k=1}^{K}$;
indices $\mathcal I$ sorted by descending score;
depth $D_t$; adaptation parameters $\Theta_e$, including robot footprint,
motion constraints, and optimization parameters.
\Ensure Execution trajectory or fallback action

\State $\Phi_t\gets\mathrm{LocalSDF}(D_t;\Theta_e)$
\State $C_t\gets\mathrm{HeatDiffusionBEV}(D_t;\Theta_e)$

\For{$k\in\mathcal I$}
  \State $P_k\gets\mathrm{LocalPrefix}(\mathcal X^{(k)};\Theta_e)$

  \If{$\mathrm{Validate}(P_k,\Phi_t;\Theta_e)$}
    \State \Return $\mathcal X^{(k)}$
  \EndIf

  \State $\Gamma_k\gets\mathrm{ClampedBSpline}(P_k)$
  \State $\mathcal N_k\gets\mathrm{ControlNormals}(\Gamma_k)$
  \State $\boldsymbol\delta^\star\gets
    \mathrm{StagedNormalLM}(\Gamma_k,\mathcal N_k,\Phi_t,C_t;\Theta_e)$
  \State $\widetilde\Gamma_k\gets
    \mathrm{UpdateControls}(\Gamma_k,\boldsymbol\delta^\star,\mathcal N_k)$

  \If{$\mathrm{Validate}(\widetilde\Gamma_k,\Phi_t;\Theta_e)$}
    \State \Return
      $\mathrm{Reassemble}(\mathcal X^{(k)},\widetilde\Gamma_k)$
  \EndIf
\EndFor

\State \Return $\mathrm{Fallback}(\Theta_e)$
\end{algorithmic}
\end{algorithm}

\section{Experiments}

We evaluate navigation performance, candidate geometry, key component contributions,
and deployment across robot platforms.
The model is trained on InternData v0.5-Full for approximately 120 hours using eight RTX 4090 GPUs,
with learning rate $3\times10^{-4}$ and batch size $48$ per GPU.
Local inference and evaluation use a single-GPU RTX 4090 workstation.

\begin{table*}[!t]
  \vspace*{6pt}
  \centering
  \caption{
  Scene-N1 simulation results.
  Bold and underlined values denote the best and second-best results;
  ``\dash'' denotes unreported results;
  $\uparrow/\downarrow$ means higher/lower is better.
  The All column uses 10:10:20:20 scene weights and ranks weighted averages before final rounding.
  $\dagger$: StartGoal setting.
  }
  \label{tab:simulation}
  \small
  \setlength{\tabcolsep}{3pt}
  \renewcommand{\arraystretch}{1.00}

  \begin{tabular*}{\textwidth}{@{\extracolsep{\fill}}lccccc@{}}
    \toprule
    \multirow{2}{*}{Method}
      & \multicolumn{2}{c}{Cluttered}
      & \multicolumn{2}{c}{InternScenes}
      & \multirow{2}{*}{All} \\
    \cmidrule(lr){2-3}
    \cmidrule(lr){4-5}
      & Easy & Hard & Home & Commercial & \\
    \midrule

    \multicolumn{6}{c}{
      \textbf{(a) PointGoal Navigation: SR/SPL (\%, $\uparrow$)}
    } \\
    \midrule

    iPlanner~\cite{Yang2023iPlanner}
      & 89.4/88.4
      & 80.3/78.8
      & 43.0/40.6
      & 54.6/52.8
      & 60.8/59.0 \\

    LoGoPlanner$^\dagger$~\cite{Peng2026LoGoPlanner}
      & \dash
      & \dash
      & 57.3/52.4
      & 67.1/63.9
      & \dash \\

    NavDP~\cite{Cai2026NavDP}
      & 92.3/90.5
      & 87.4/84.9
      & 60.0/55.6
      & 71.4/68.2
      & 73.8/70.5 \\

    WAM-Nav~\cite{Yang2026WAMNav}
      & \second{93.8}/\best{91.6}
      & \second{88.9}/\second{86.4}
      & \second{61.4}/\best{58.6}
      & 77.4/\second{75.3}
      & \second{76.7}/\second{74.3} \\

    SanD-Planner~\cite{Wang2026SanDPlanner}
      & 71.1/68.5
      & 77.5/74.0
      & 58.6/52.3
      & \second{78.3}/71.5
      & 70.4/65.0 \\

    \textbf{ArcDP}
      & \best{94.7}/\second{91.4}
      & \best{89.2}/\best{86.7}
      & \best{61.9}/\second{57.9}
      & \best{79.2}/\best{76.6}
      & \best{77.7}/\best{74.5} \\

    \midrule
    \multicolumn{6}{c}{
      \textbf{(b) PointGoal Raw Candidate Geometry:}
      $V_\kappa$ (m$^{-2}$, $\downarrow$)/
      $F_{\mathrm{geo}}$ (\%, $\uparrow$)
    } \\
    \midrule

    NavDP~\cite{Cai2026NavDP}
      & \best{1.06}/\second{96.83}
      & 1.11/96.71
      & 1.42/\second{95.43}
      & 1.17/\second{96.70}
      & 1.23/\second{96.30} \\

    SanD-Planner~\cite{Wang2026SanDPlanner}
      & 1.12/95.51
      & \second{0.93}/\best{97.82}
      & \best{1.04}/90.15
      & \second{1.09}/89.84
      & \best{1.05}/92.22 \\

    \textbf{ArcDP}
      & \second{1.07}/\best{97.33}
      & \best{0.91}/\second{97.60}
      & \second{1.14}/\best{95.45}
      & \best{1.03}/\best{98.39}
      & \second{1.05}/\best{97.10} \\

    \midrule
    \multicolumn{6}{c}{
      \textbf{(c) NoGoal Exploration: Explored Area (m$^2$)/
      Episode Duration (s), $\uparrow$}
    } \\
    \midrule

    ViNT~\cite{Shah2023ViNT}
      & 55.3/20.3
      & 46.6/18.9
      & 20.8/31.5
      & 22.4/27.2
      & 31.4/26.1 \\

    NoMaD~\cite{Sridhar2024NoMaD}
      & 119.4/48.1
      & 85.7/36.6
      & 21.7/27.8
      & 23.4/29.7
      & 49.2/33.3 \\

    NavDP~\cite{Cai2026NavDP}
      & 315.6/112.7
      & 274.1/106.2
      & 34.1/35.0
      & 43.9/36.2
      & 124.3/60.2 \\

    WAM-Nav~\cite{Yang2026WAMNav}
      & \second{320.4}/\second{115.2}
      & \best{281.7}/\best{108.6}
      & \best{36.8}/\best{38.3}
      & \second{45.5}/\second{40.2}
      & \best{127.8}/\second{63.5} \\

    \textbf{ArcDP}
      & \best{326.1}/\best{116.8}
      & \second{278.5}/\second{106.9}
      & \second{34.3}/\second{36.8}
      & \best{46.2}/\best{41.8}
      & \second{127.6}/\best{63.5} \\

    \bottomrule
  \end{tabular*}
\end{table*}

\subsection{Simulation Evaluation}

\textbf{Evaluation setup.}
We evaluate PointGoal navigation and NoGoal exploration with a Clearpath Dingo
on Scene-N1 in NVIDIA Isaac Sim.
Scene-N1 contains 10 Cluttered-Easy, 10 Cluttered-Hard,
20 InternScenes-Home, and 20 InternScenes-Commercial
scenes~\cite{Yang2026WAMNav,Zhong2025InternScenes}, with 100 episodes per scene
and 6000 per task.
PointGoal specifies a goal, evaluating goal reaching and path efficiency
with success rate (SR) and success weighted by path length (SPL).
NoGoal measures coverage and sustained operation without a destination
using explored area and episode duration, with a limit of 120s.
We evaluate all raw PointGoal candidates using total variation of curvature per unit arc length,
$V_\kappa$ ($\text{m}^{-2}$), and geometric feasibility rate, $F_{\mathrm{geo}}$ (\%).
Lower $V_\kappa$ indicates smoother curvature variation;
$F_{\mathrm{geo}}$ is the proportion satisfying both curvature and local curvature change rate constraints.
Fig.~\ref{fig:environments} shows representative environments.

\textbf{Baselines.}
A comparison of representative learning-based visual navigation methods is conducted.
Per-category simulation results for iPlanner, ViNT, NoMaD, NavDP, and WAM-Nav
are from WAM-Nav's public evaluation~\cite{Yang2026WAMNav};
LoGoPlanner results are from its original paper~\cite{Peng2026LoGoPlanner}.
We evaluate SanD-Planner over 6000 episodes with the same scene split and PointGoal protocol.
For PointGoal, LoGoPlanner uses StartGoal to estimate the body-frame goal
from the initial goal and visual history. Other methods receive simulator-updated goals.
Table~\ref{tab:simulation} reports navigation performance and raw candidate geometry.

\begin{figure}[!t]
  \centering
  \includegraphics[width=0.94\columnwidth]{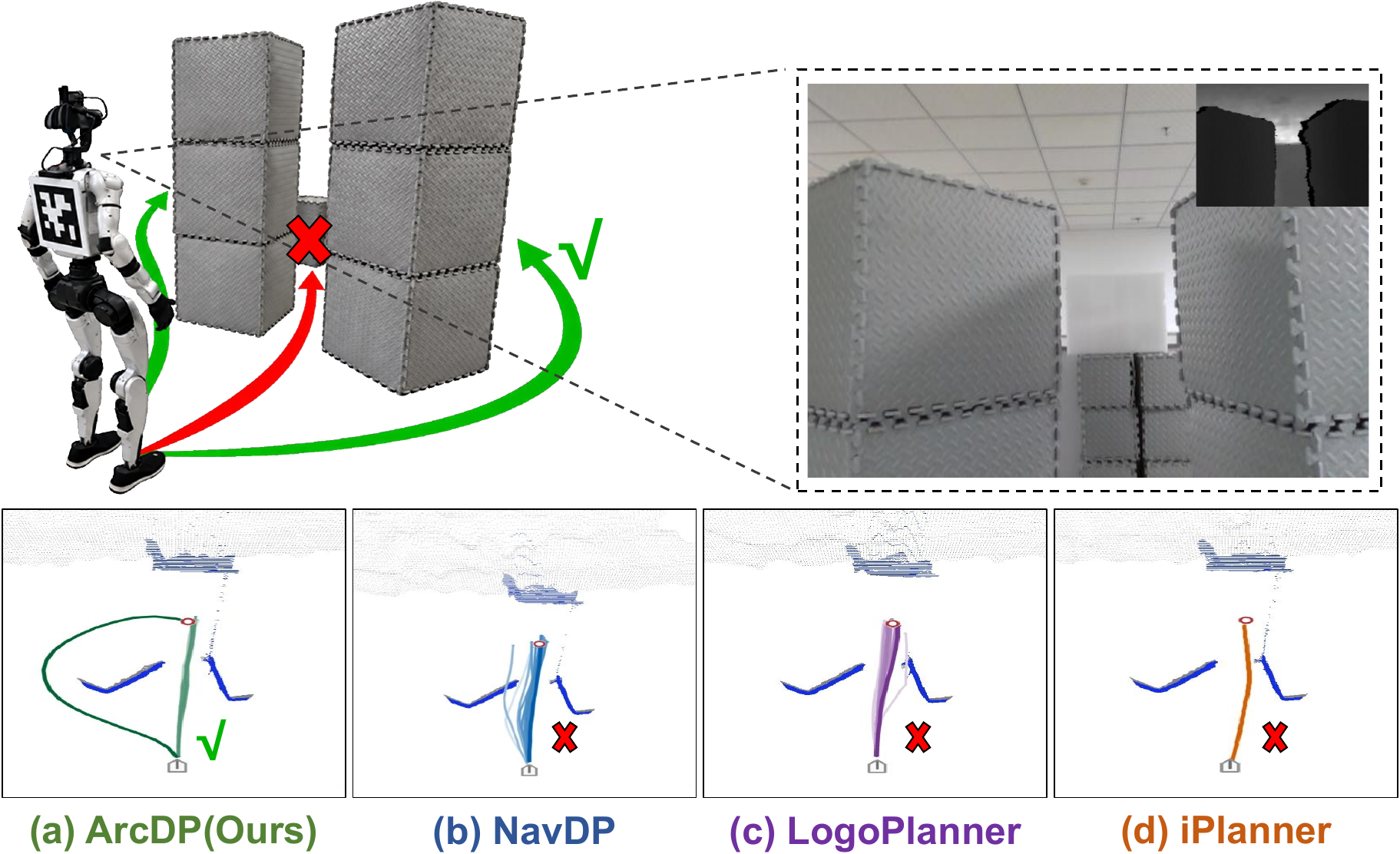}
  \caption{
  Candidate and execution trajectories on Unitree G1 at a gap with insufficient clearance.
  ArcDP and the baselines propose candidates through the gap.
  After detecting that direct passage would cause a collision, adaptation refines ArcDP's candidate
  into an execution trajectory attempting a left-side detour.
  }
  \label{fig:real_compare}
\end{figure}

\textbf{Results and analysis.}
ArcDP achieves the highest PointGoal SR and SPL at 77.7\%/74.5\%.
The largest gains over NavDP~\cite{Cai2026NavDP} occur in Commercial: 7.8 and 8.4 percentage points in SR and SPL.
Fewer unnecessary detours around structured and complex obstacles and fewer collisions from insufficient clearance were observed, thereby improving path efficiency and traversal.
In Cluttered, SanD-Planner~\cite{Wang2026SanDPlanner} frequently switched
between left and right bypasses across replanning steps,
causing repeated direction changes during tracking
and missed opportunities to pass obstacles.

ArcDP achieves curvature smoothness comparable to SanD-Planner~\cite{Wang2026SanDPlanner}
and the highest overall proportion of geometrically feasible candidates.
In Commercial, it reduces raw candidate $V_\kappa$ to 1.03
and increases $F_{\mathrm{geo}}$ to 98.39\%.

In NoGoal, ArcDP records 127.6~m$^2$ of overall explored area
and a 63.5~s episode duration.
It exceeds WAM-Nav on both metrics in Easy and Commercial,
but has slightly lower overall coverage and comparable overall duration.
The gains are consistent with improved trajectory geometry
and fewer observed failures from obstacle contact.

\begin{figure*}[!t]
  \vspace*{4pt}
  \centering
  \includegraphics[width=0.90\textwidth]{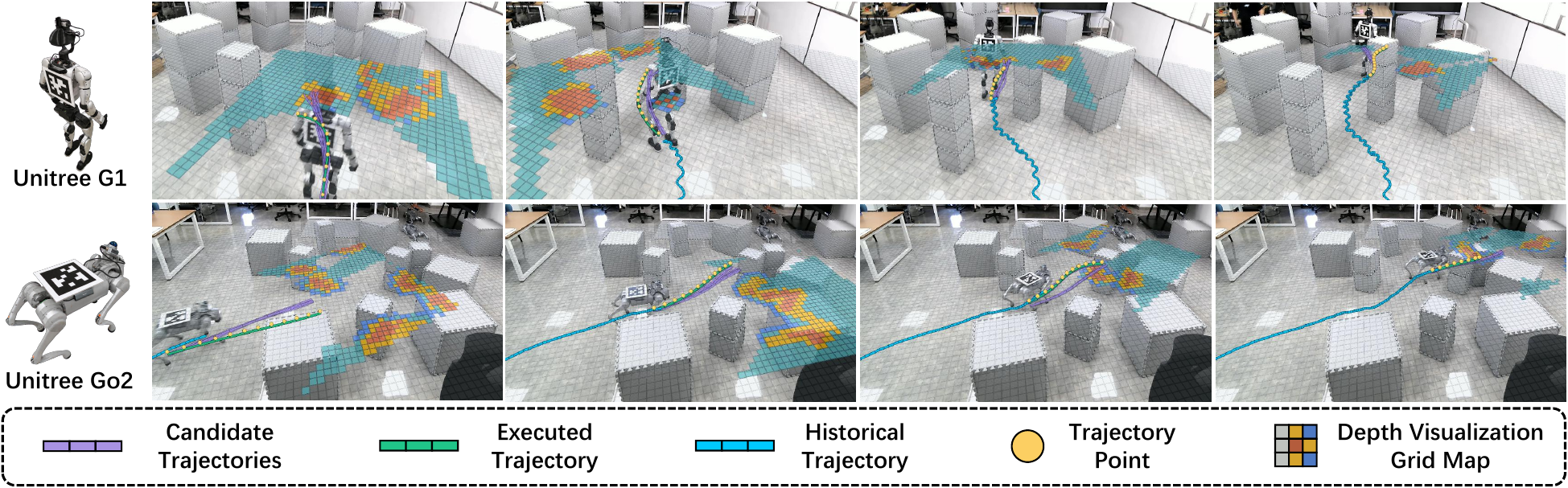}
  \caption{
  Complete ArcDP PointGoal runs in Lab: Unitree G1 (top), Go2 (bottom),
  showing candidate/execution trajectories, traveled paths,
  and depth-based obstacle visualization.
  }
  \label{fig:real_arcdp}
\end{figure*}

\begin{table}[!tb]
  \centering
  \caption{
  ArcDP component ablations.
  OTB: Ordered Trajectory Bridge; PointGoal: SR/SPL (\%); NoGoal: explored area (m$^2$)/episode duration (s).
  Scene weights follow Table~\ref{tab:simulation}.
  Bold and underlining denote the best and second-best results.
  }
  \label{tab:ablation}
  \footnotesize
  \setlength{\tabcolsep}{1pt}
  \renewcommand{\arraystretch}{1.12}

  \begin{tabular*}{\columnwidth}{@{\extracolsep{\fill}}lccccc@{}}
    \toprule
    Variant
      & OTB
      & \shortstack{Scale\\cond.}
      & \shortstack{Exec.\\adapt.}
      & \shortstack{PointGoal\\SR/SPL}
      & \shortstack{NoGoal\\Area/Dur.} \\
    \midrule

    Unstructured
      & & $\checkmark$ & $\checkmark$
      & 45.5/42.5
      & 32.9/\best{49.1} \\

    w/o Scale Cond.
      & $\checkmark$ & & $\checkmark$
      & 33.5/31.2
      & 29.3/24.5 \\

    w/o Adapt.
      & $\checkmark$ & $\checkmark$ &
      & \second{47.2}/\second{46.0}
      & \second{42.1}/39.8 \\

    \textbf{ArcDP}
      & $\checkmark$ & $\checkmark$ & $\checkmark$
      & \best{51.3}/\best{48.5}
      & \best{44.2}/\second{41.0} \\

    \bottomrule
  \end{tabular*}
\end{table}

\subsection{Ablation Studies}

We conduct ablation studies on the PointGoal and NoGoal tasks to examine how the Ordered Trajectory Bridge, scale conditions, and execution adaptation improve the navigation performance of our method.
All models are trained on InternData v0.5-mini for 8 epochs
and evaluated in the same 60 simulated scenes, and the configurations and results are shown in Table~\ref{tab:ablation}.
`Unstructured' replaces OTB with an unstructured Gaussian source.
`w/o Scale Cond.' removes explicit scale input and scale-conditioned visual modulation,
retaining trajectory normalization and physical rescaling.
`w/o Adapt.' removes only execution-time adaptation,
retaining the full model's generation and scoring configurations.

\begin{itemize}
  \setlength{\itemsep}{2pt}
  \setlength{\parsep}{0pt}
  \setlength{\topsep}{3pt}

  \item \textbf{Ordered Trajectory Bridge.}
  Replacing OTB with an unstructured source reduces PointGoal SR
  by 5.8 percentage points and NoGoal coverage by 11.3~m$^2$.
  Despite longer NoGoal episodes, we observed more abrupt curvature changes
  in generated trajectories and frequent side-to-side oscillations during robot tracking.
  The extra running time therefore does not translate into greater coverage.
  These results indicate that OTB's conditional geometric prior
  helps generate more coherent candidates for stable tracking.

  \item \textbf{Scale conditioning.}
  Removing scale conditioning reduces PointGoal SR and SPL by 17.8 and 17.3 percentage points,
  the largest drop among variants.
  Predicted trajectory extent deviated from range,
  avoidance maneuvers mismatched obstacle geometry,
  and candidate ranking inconsistently selected better bypasses.
  This indicates scale conditioning affects generation and evaluation;
  normalization and rescaling alone cannot maintain full-model performance.

  \item \textbf{Execution adaptation.}
  With generation and scoring unchanged, removing execution adaptation reduces
  PointGoal SR and SPL by 4.1 and 2.5 percentage points, respectively, and NoGoal coverage by 2.1~m$^2$
  relative to the full model.
  The robot occasionally brushed against obstacles, sometimes becoming stuck and failing.
  These results show that local geometric refinement incorporating robot dimensions and motion constraints
  can further improve candidate execution performance.
\end{itemize}

\begin{table}[!tb]
  \vspace{6pt}
  \centering
  \caption{
  Complete-system real-world evaluation.
  PointGoal: successes/trials; NoGoal: duration (s)/distance (m) of the longest-distance episode.
  Bold indicates the best value per metric within each platform and scene.
  }
  \label{tab:realworld}
  \footnotesize
  \setlength{\tabcolsep}{0.7pt}
  \renewcommand{\arraystretch}{1.12}

  \begin{tabular*}{\columnwidth}{@{\extracolsep{\fill}}lcccccc@{}}
    \toprule
    \multicolumn{7}{c}{\textbf{(a) PointGoal Navigation}} \\
    \midrule

    \multirow{2}{*}{Method}
      & \multicolumn{3}{c}{Unitree Go2}
      & \multicolumn{3}{c}{Unitree G1} \\
    \cmidrule(lr){2-4}
    \cmidrule(lr){5-7}
      & Lab & Hall & Street & Lab & Hall & Street \\
    \midrule

    iPlanner~\cite{Yang2023iPlanner}
      & 2/10 & 5/10 & 3/10
      & 0/10 & 3/10 & 2/10 \\

    LoGoPlanner~\cite{Peng2026LoGoPlanner}
      & 4/10 & 6/10 & 5/10
      & 2/10 & 5/10 & 4/10 \\

    NavDP~\cite{Cai2026NavDP}
      & 5/10 & 8/10 & 6/10
      & 4/10 & \best{8/10} & 3/10 \\

    \textbf{ArcDP}
      & \best{8/10} & \best{9/10} & \best{7/10}
      & \best{7/10} & \best{8/10} & \best{6/10} \\

    \bottomrule
  \end{tabular*}

  \vspace{5pt}

  \begin{tabular*}{\columnwidth}{@{\extracolsep{\fill}}lcccc@{}}
    \toprule
    \multicolumn{5}{c}{
      \textbf{(b) NoGoal Exploration: Duration/Distance}
    } \\
    \midrule

    \multirow{2}{*}{Method}
      & \multicolumn{2}{c}{Unitree Go2}
      & \multicolumn{2}{c}{Unitree G1} \\
    \cmidrule(lr){2-3}
    \cmidrule(lr){4-5}
      & Hall & Street & Hall & Street \\
    \midrule

    ViNT~\cite{Shah2023ViNT}
      & 26/7.7
      & 22/9.3
      & 17/4.6
      & 22/4.1 \\

    NoMaD~\cite{Sridhar2024NoMaD}
      & 58/18.4
      & 61/22.1
      & 56/19.4
      & 67/20.2 \\

    NavDP~\cite{Cai2026NavDP}
      & 110/42.7
      & 95/\best{39.5}
      & 79/30.9
      & 84/33.6 \\

    \textbf{ArcDP}
      & \best{122}/\best{45.0}
      & \best{97}/34.4
      & \best{113}/\best{43.2}
      & \best{93}/\best{35.5} \\

    \bottomrule
  \end{tabular*}
\end{table}

\subsection{Real-World Evaluation}

\textbf{Deployment and evaluation.}
We evaluate PointGoal and NoGoal on the Unitree Go2 quadruped and G1 humanoid.
Both carry a RealSense D435i depth camera providing aligned RGB-D images.
Tests cover a narrow obstacle maze (Lab), spacious halls and corridors (Hall),
and a street with complex obstacles and moving pedestrians (Street).
FAST-LIO2~\cite{Xu2022FASTLIO2} estimates robot poses and supports relative goal computation.
Fig.~\ref{fig:teaser} shows representative scenes.

PointGoal success requires staying within the goal neighborhood;
we report successful trials out of 10 per setting.
NoGoal ends upon collision, human intervention, or prolonged stagnation.
We report the longest distance and its duration among 10 trials.
Table~\ref{tab:realworld} reports quantitative results.

\textbf{Results and analysis.}
ArcDP achieves the most successes in Lab: 8/10 on Go2 and 7/10 on G1
(Fig.~\ref{fig:real_arcdp}).
In the narrow maze, execution adaptation helped identify paths with sufficient
clearance for the robot within the observed region.
Fig.~\ref{fig:real_compare} compares methods in a representative scenario.
Hall's long, spacious passages test goal-directed navigation,
where NavDP~\cite{Cai2026NavDP} and ArcDP perform well.
LoGoPlanner's~\cite{Peng2026LoGoPlanner} lower performance
may reflect goal-position estimation errors.
In Street, ArcDP achieves more successes through fewer collisions,
although the robot can collide with complex obstacles outside its field of view.

ArcDP travels farthest in three of four platform--scene combinations,
including 43.2~m for G1 in Hall.
On Go2 in Street, ArcDP runs longer but travels less than NavDP~\cite{Cai2026NavDP}.
Complex obstacles lead to more frequent trajectory rejection during safety checks, and safety fallback behavior reduces the time spent making progress.

\section{Conclusion and Future Work}
The proposed ArcDP centers on absolute trajectory representation and builds a diffusion-based trajectory generation framework through problem normalization, structured guidance, and execution adaptation. It eliminates local error propagation from incremental accumulation, with simulations and real-robot experiments confirming improved trajectory quality and executability. Absolute trajectory representation preserves overall geometric correlations while supporting local corrections. Future work can leverage its spatial interpretability and robot motion constraints into denoising to improve executability in complex environments.

\FloatBarrier

\end{document}